\documentclass{article}
\usepackage{microtype}
\usepackage{graphicx}
\usepackage{booktabs}
\usepackage{hyperref}
\usepackage{multirow}

\usepackage[preprint]{icml2027}
\usepackage{amsmath,amssymb}
\usepackage{colortbl}
\definecolor{TableGroup}{HTML}{E4E4FF}
\definecolor{TableHighlight}{HTML}{F2F2F2}
\newcommand{\method}{TQR}

\definecolor{accent}{RGB}{8,90,101}
\definecolor{slate}{RGB}{51,73,106}
\definecolor{tint}{RGB}{235,245,245}
\newcommand{\gain}[1]{\textcolor{accent}{\textbf{+#1}}}

\usepackage{tabularx}

\newcommand{\TQRMainGroup}[1]{%
    \multicolumn{5}{@{}>{\columncolor{TableGroup}[0pt][0pt]}l@{}}%
        {\hspace*{\tabcolsep}\textit{#1}}\\%
}

\newcommand{\TQRDataGroup}[1]{%
    \multicolumn{7}{@{}>{\columncolor{TableGroup}[0pt][0pt]}l@{}}%
        {\hspace*{\tabcolsep}\textit{#1}\hspace*{\tabcolsep}}\\%
}

\icmltitlerunning{After the Lookup: Temporal Query Rebasing for Long-Horizon Memory}
\begin{document}
\twocolumn[
\icmltitle{After the Lookup: Temporal Query Rebasing for Long-Horizon Memory}
\begin{icmlauthorlist}
    \icmlauthor{Jiayu Ying}{ecnu}
\end{icmlauthorlist}
\icmlaffiliation{ecnu}{East China Normal University,
Shanghai, China}
\icmlcorrespondingauthor{Jiayu Ying}
{51295901118@stu.ecnu.edu.cn}
\icmlkeywords{long-horizon memory, temporal question
answering, language models}
\vskip 0.3in
]
\printAffiliationsAndNotice{}
\hypersetup{pdfsubject={Research preprint on temporal question answering}}
\raggedbottom

\begin{abstract}
In long-horizon memory tasks, retrieving relevant evidence can
itself accomplish part of the reasoning required to answer a
user's question. However, presenting the original question
alongside the retrieved evidence leaves the language model
to determine which operations have already been performed
and which remain to be completed. We investigate retrieval
as a form of \emph{partial query execution} and study how
the question presented to the language model should evolve
as the memory system fulfills parts of the original request.
Our starting observation is that extending a history can
change the relative temporal offset required to locate a
past state while leaving the underlying reading task
unchanged. Building on this observation, we introduce
\textbf{T}emporal \textbf{Q}uery \textbf{R}ebasing (TQR),
a training-free method that reformulates historical
questions relative to the state reached by the memory
system. TQR identifies the sequence of events defining
the temporal offset and accounts for the portion already
resolved during retrieval, allowing the language model
to focus on the remaining information request.
With Qwen3-4B, TQR outperforms the strongest baselines
by \textbf{6.28}, \textbf{6.70}, and \textbf{21.19}
percentage points on Git Commits,
Wiki Revisions, and bAbI, respectively.
These improvements persist with Qwen3.6-35B-A3B,
with which TQR achieves \textbf{state-of-the-art (SOTA)}
performance on all three datasets.
On ValidMem, TQR outperforms the strongest baseline
by \textbf{5.58} percentage points.
\end{abstract}

\section{Introduction}

\label{sec:intro}

\begin{figure}[!t]
    \centering
    \includegraphics[width=\columnwidth]{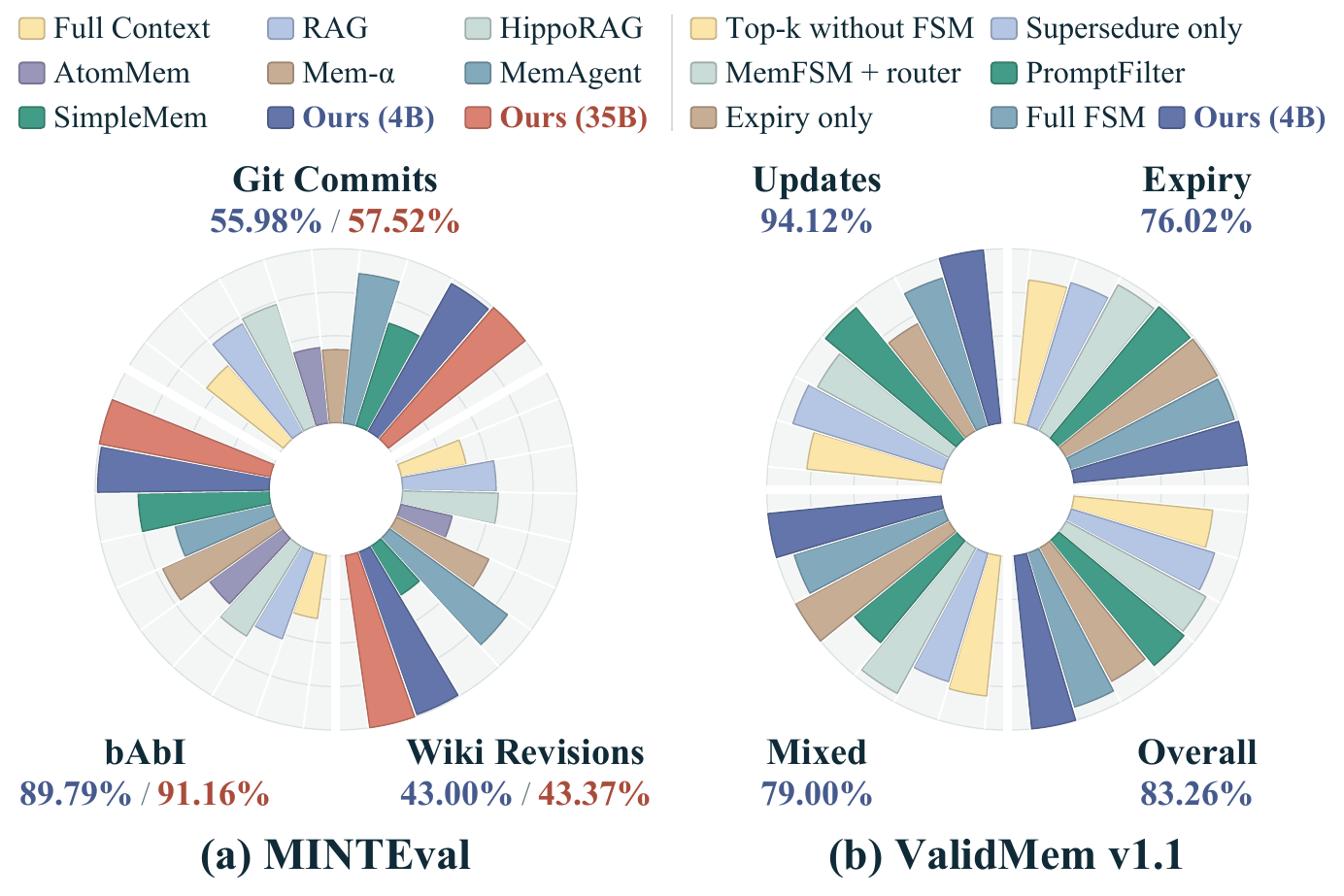}
    \caption{%
        \textbf{MINTEval and ValidMem v1.1 results.}
        We report macro EM on MINTEval and accuracy on ValidMem.
        Bar length is $x/x_{\max}$, where $x_{\max}$ is the
        highest score in each sector. Outer labels show TQR's
        raw scores (\%) with Qwen3-4B (blue) and
        Qwen3.6-35B-A3B (red).
    }
    \label{fig:tqr-overview}
    \vspace{-8pt}
\end{figure}

\begin{figure*}[t]
    \centering
    \includegraphics[width=\textwidth]{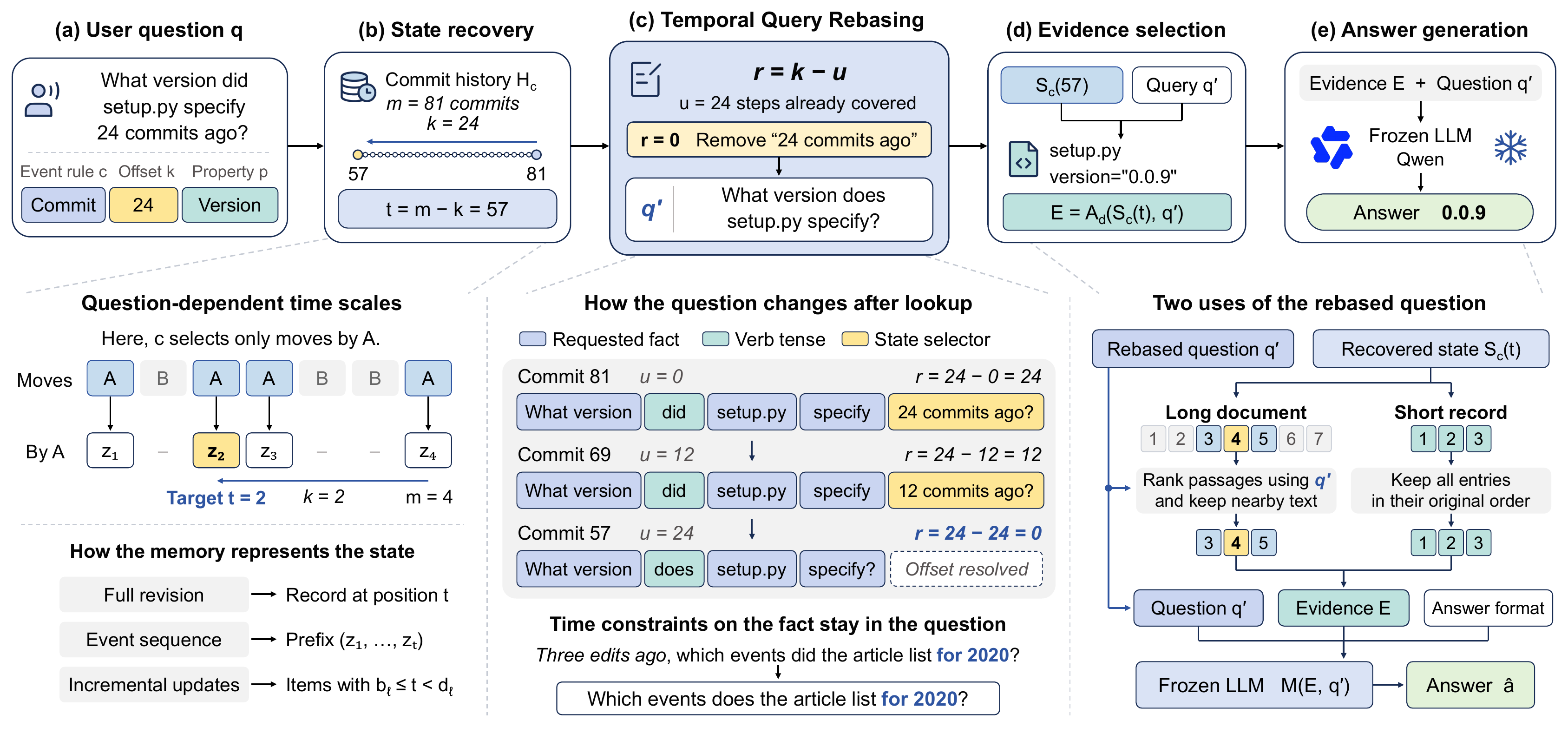}
    \caption{\textbf{Temporal Query Rebasing.}
    \textbf{(a--b)} The original question specifies the event sequence, the offset, and the requested property. The memory system uses the sequence and offset to recover the target state.
    \textbf{(c)} TQR accounts for the steps completed by the lookup. When $u=k$, the remaining offset is zero.
    \textbf{(d--e)} The rebased question $q'$ guides both evidence selection within the recovered state and answer generation from the selected evidence.}
    \label{fig:framework}
    \vspace{-8pt}
\end{figure*}

Answering a single user question can require a language model agent to perform a sequence of operations over its accumulated experience \citep{yao2023react,packer2023memgpt}. Throughout this process, the user's objective remains fixed, while the work required to achieve it changes as the agent completes each operation. This distinction is particularly important in long-horizon interaction. As more observations accumulate, the same entities may appear repeatedly in different states, and evidence from different stages of the interaction may support different answers. To answer a question about an earlier state, the agent may delegate a substantial part of the task to an external memory system before a language model reads the evidence.

A common approach to retrieval-augmented generation is to condition the language model on the original question together with the evidence returned by a retriever \citep{lewis2020rag}. Recent work has explored how to reformulate the question to improve retrieval \citep{ma2023rewrite} and how intermediate reasoning can guide subsequent searches \citep{trivedi2023ircot}. In long-horizon memory, agents can further organize information across successive observations \citep{memagent,simplemem}, recover earlier versions of stored information \citep{chrono}, and identify time intervals relevant to the request \citep{tider}. These advances raise a complementary question about what happens after retrieval. \textbf{When a memory system has already carried out part of a user request, can a language model make better use of the same evidence if it is asked only to complete the remaining task?}

We investigate this question by viewing retrieval as a form of \emph{partial query execution}. A historical question often specifies both how to locate a past state and what information to obtain from that state \citep{kim2026tdbench,xu-etal-2026-tshmem}. How much of this task remains for the language model depends on what the memory system has already done. For example, a memory system may return observations from several points in the history \citep{liu-etal-2026-temporal}. The language model must then use the temporal expression in the question to determine which of these observations correspond to the requested state before extracting the relevant information \citep{zhu-etal-2025-evolvebench}. Alternatively, the memory system may itself use the same temporal expression to locate and reconstruct the requested state during retrieval. In this case, the temporal part of the question has already been resolved, and the model only needs to extract the requested information from the supplied state. When given the original question in both cases, the model must infer which steps it still needs to perform. We study how the agent can use its knowledge of the steps completed during retrieval to make the remaining task explicit in the question it passes to the language model.

Relative time makes this distinction particularly clear. Consider a user who asks about the same property of a past state at two different points in an ongoing interaction. Each time, the user specifies how many steps to go back from the end of the history \citep{su2025normalization}. As the history grows, the number of steps needed to reach that state increases. The two questions therefore require different offsets even though the user is asking for the same information. Once the memory system recovers the requested state, the language model can use the same evidence to answer both questions. This suggests that the model's task should remain the same regardless of how far the memory system had to go back.

Building on this observation, we introduce TQR, a training-free method for expressing a question relative to the state reached by the memory system. We first identify which events advance the sequence specified by the question. This step accounts for interleaved histories in which the relevant unit of progress may be a change to an individual entity or an update to the entire system. We then express the remaining temporal operation relative to the new endpoint. If the user requests a state $k$ steps in the past and the memory system has moved back $u$ steps along the same sequence, the remaining offset is $k-u$. We focus on the case $u=k$. Here, TQR removes the relative condition used to locate the state while preserving any temporal constraints on the facts being queried.

Even after the requested historical state has been located, the question may still be used at two stages. The agent first uses the question to select relevant evidence from the recovered state. The language model then uses the question together with the selected evidence to generate an answer \citep{joren2025sufficient,hsia2025ragged}. Reformulating the question may therefore improve performance by changing which evidence is retrieved, how the language model interprets that evidence, or both. To separate the contributions of these two stages, we conduct a $2\times2$ factorial experiment on Git Commits. Specifically, we fix the requested historical state and retrieve evidence using either the original question or the rebased question. For each set of retrieved evidence, we then ask the language model to answer the original and rebased questions in separate runs. We also compare TQR with a reminder that explicitly tells the model which temporal operation has been completed while retaining the original question. This comparison examines whether reformulating the remaining task provides a benefit even when the model is told what the memory system has done.

With Qwen3-4B model, TQR outperforms all seven baselines on three datasets from MINTEval. With Qwen3.6-35B-A3B, TQR further achieves SOTA EM on Git Commits,
Wiki Revisions, and bAbI 
(Figure~\ref{fig:tqr-overview}). On ValidMem, where memories can be updated or expire, TQR achieves 83.26\% accuracy, outperforming the strongest baseline by 5.58 percentage points under the same judging panel (Table~\ref{tab:validmem}). Our \hyperref[sec:ablation]{ablation study} on Git Commits shows that rewriting only the question presented to the language model substantially improves exact match even when the retrieval query remains unchanged. We observe a similar pattern on TempReason L3 (Appendix~\ref{app:tempreason}). These results suggest that how an agent formulates a question after retrieval can substantially affect how well the language model uses the evidence it has already obtained.

In summary, we make three main contributions.
\begin{itemize}
    \item \textbf{Retrieval as partial query execution.} We observe that retrieval can already accomplish part of what a user asks an agent to do. We show how this observation informs the way an agent should formulate the question it presents to a language model after retrieval.

    \item \textbf{Temporal Query Rebasing.} We introduce TQR, a training-free method that adjusts relative time expressions according to how far the memory system has already moved back through a history. Once the requested state has been recovered, TQR allows the model to focus directly on what the user wants to know about that state.

    \item \textbf{Consistent performance gains across tasks.} In our comparisons, TQR achieves \textbf{SOTA} performance on Git Commits, Wiki Revisions, bAbI, ValidMem, and TempReason L3. Our ablations show that rewriting the question alone substantially improves accuracy even when the evidence remains unchanged.
\end{itemize}

\section{Related Work}

\textbf{Long-horizon agent memory.}
MemAgent learns to update a compact memory while
processing successive segments of a long input
\cite{memagent}.
SimpleMem compresses interactions into indexed memory
units and adjusts the scope of retrieval according to
the user query \cite{simplemem}.
Zep records the validity intervals of facts in a
temporal knowledge graph \cite{rasmussen2025zep}.
ChronoMem supports rollback to earlier memory states
by matching natural language requests to stored
snapshots \cite{chrono}.
More recently, MemFSM distinguishes between superseded
and expired facts when selecting memories for current
and historical queries \cite{zhou-etal-2026-validity}.
LoCoMo and LongMemEval evaluate long-term memory
across multiple conversational sessions
\cite{maharana-etal-2024-evaluating, wu2025longmemeval}.
MINTEval further studies how updates to multiple targets
within a shared history affect recall and aggregation
\cite{mint}.
We investigate how recovering an earlier memory state
affects the question an agent presents to the language model.

\textbf{Temporal question answering and retrieval.} SituatedQA studies how the answer to a given question varies with the time at which it is asked \cite{zhang-choi-2021-situatedqa}. PAT-Questions focuses on questions anchored to the present, while TempReason also evaluates reasoning about the relative order of events \cite{meem-etal-2024-pat, tan-etal-2023-towards}. TEQUILA decomposes temporal questions into subquestions and applies interval constraints to their answers \cite{tequila}. FAITH extends temporal reasoning to heterogeneous evidence from knowledge bases, text, and tables \cite{faith}. STAIR uses a deterministic automaton to execute temporal operations over ordered facts \cite{stair}. For long-horizon agents, TIDER learns to localize relevant time intervals and combines temporal and semantic retrieval \cite{tider}. TQR investigates relative time in evolving histories, where each additional event in the relevant sequence increases the offset required to locate a given state. Our contribution is to use the steps already taken by the memory system to express the remaining offset relative to the recovered state.

\textbf{Question rewriting for retrieval and answer generation.} CANARD pairs conversational questions with self-contained rewrites that resolve references to earlier turns \cite{elgohary-etal-2019-unpack}. QReCC provides separate annotations for question rewriting, passage retrieval, and reading comprehension \cite{anantha-etal-2021-open}. Experiments on TREC CAsT and QuAC show greater sensitivity to question wording in passage ranking than in answer extraction \cite{vakulenko-etal-2020-wrong}. For retrieval-augmented language models, Rewrite-Retrieve-Read learns to reformulate search queries using feedback from a frozen language model \cite{ma2023rewrite}. IRCoT uses intermediate reasoning steps to guide subsequent retrieval \cite{trivedi2023ircot}. TimeR$^4$ uses retrieved facts to make implicit time constraints explicit for a subsequent search \cite{qian-etal-2024-timer4}. Our setting involves questions for which the memory system has already executed the temporal operation. We vary the query used for evidence selection and the question used for answer generation, allowing us to study the effect of rewriting the remaining request while holding the evidence fixed.

\section{Method}
\label{sec:method}

We introduce TQR for answering questions over long histories. TQR identifies the sequence of events over which a relative time expression is defined. It then accounts for the steps completed during retrieval when formulating the question for the language model. Here, \emph{rebasing} preserves the requested state and property while changing the point from which a relative time expression is evaluated (Figure~\ref{fig:framework}). Algorithm~\ref{alg:tqr} summarizes the procedure for a complete lookup.

\begin{algorithm}[t]
\caption{Temporal Query Rebasing}
\label{alg:tqr}
\small
\begin{algorithmic}[1]
\STATE \textbf{Require:} History $H$, source $d$, question $q$, frozen model $M$
\STATE $(c,k,p)\gets \operatorname{Parse}_d(q)$
\STATE $m\gets 0$
\FOR{each event $z$ extracted from $H$ in time order}
    \IF{$z$ matches the selection rule $c$}
        \STATE $m\gets m+1$, \quad $z_m\gets z$
    \ENDIF
\ENDFOR
\STATE $t\gets m-k$
\IF{$H$ records incremental updates}
    \STATE $S_c(t)\gets \{\ell\mid b_\ell\leq t<d_\ell\}$
\ELSIF{$H$ stores full revisions}
    \STATE $S_c(t)\gets \operatorname{Text}(z_t)$
\ELSE
    \STATE $S_c(t)\gets (z_1,\ldots,z_t)$
\ENDIF
\STATE $q'\gets \mathcal{R}_d(q,p,0)$
\STATE $E\gets A_d(S_c(t),q')$
\STATE \textbf{return} $M(E,q')$
\end{algorithmic}
\end{algorithm}

\subsection{Event Sequences and Historical States}
\label{sec:sequence}

Let $H=(e_1,\ldots,e_T)$ denote a history of observations from source $d$, ordered by their occurrence. We consider a question $q$ asking for a property of a state $k$ steps in the past. We use $c$ to specify which events count as steps and $p$ to denote the property to be evaluated at the requested state. As illustrated in Figure~\ref{fig:framework}(a), the pair $(c,k)$ determines the position of interest, while $p$ determines the information to extract at that position.

\textbf{Constructing the event sequence.}
An observation may update several entities, and successive observations may concern different entities. We therefore construct the sequence $H_c=(z_1,\ldots,z_m)$ by retaining the events specified by $c$ in chronological order. Each $z_i$ is associated with its source observation in $H$. For a history of revisions, each revision advances the sequence even if the requested property remains unchanged. For an entity-specific history, $c$ restricts the sequence to the entity and action specified in the question. We preserve repeated values since each occurrence can advance the sequence by one step.

\textbf{Locating the requested state.}
Let $S_c(i)$ denote the state immediately following event $z_i$. We index positions from one and measure the offset from the latest position $m$. For $0\leq k<m$, the target position $t$ and the corresponding answer $a^\star$ are
\begin{equation}
    t=m-k, \qquad a^\star=p\big(S_c(t)\big).
    \label{eq:target}
\end{equation}
Here, $k=0$ selects the latest state. An ordinal request for the $n$th most recent event gives $k=n-1$, since the latest event occupies the first position in reverse chronological order. We use source-specific patterns in the question text to identify the event type, entity constraints, and offset. We retain the words specifying $p$ in the question. The value of $p$ at the selected state is determined during answer generation.

\subsection{Temporal Query Rebasing}
\label{sec:rebasing}

In Eq.~\eqref{eq:target}, the user counts back $k$ steps from the latest state $S_c(m)$. When formulating the question for the language model, TQR uses the state returned by the memory system as the new reference point. We use $u$ to denote the number of steps between these two reference points in $H_c$. If the memory system returns $S_c(i)$, then $u=m-i$, with $0\leq u\leq k$. A direct lookup of $S_c(t)$ therefore gives $u=k$, even if the system skips all intermediate states.

\textbf{Remaining temporal offset.}
After the lookup, the new endpoint is $m-u$. Applying the original offset $k$ from this endpoint would give $(m-u)-k=t-u$, moving $u$ steps past the target. We therefore choose the remaining offset $r$ to satisfy
\begin{align}
    (m-u)-r &= m-k, \nonumber\\
    r &= k-u.
    \label{eq:residual}
\end{align}
Here, $k$ and $u$ are measured along the same sequence $H_c$. Events excluded by $c$ leave both offsets unchanged. When $u=0$, Eq.~\eqref{eq:residual} retains the original offset. When $u=k$, the endpoint coincides with the requested position and the remaining offset is zero.

\textbf{Reformulating the question.}
Let $\mathcal{R}_d$ denote the rewriting procedure for source $d$. We construct the question presented to the language model as
\begin{equation}
    q'=\mathcal{R}_d(q,p,r).
    \label{eq:rewrite}
\end{equation}
We focus on complete lookups, where $u=k$ (Figure~\ref{fig:framework}(b--c)). In this case, the state supplied by the memory system provides the reference point for $q'$. We use the event type and offset identified in Section~\ref{sec:sequence} to locate the clause that selected the state. For repository histories, we remove the commit offset while preserving file paths, field names, and quoted literals. For article histories, we replace the phrase identifying a revision with a reference to the supplied text. For event sequences, we express the request in the present tense relative to the last retained event. In each case, the rewrite preserves the entity, the requested attribute, and any temporal conditions that the model must evaluate within the selected state.

\textbf{Consistency across history lengths.}
Consider an extension of $H$ containing $\Delta$ additional events selected by $c$. A request for the same property at the same position now specifies an offset of $k+\Delta$ from position $m+\Delta$. Since $(m+\Delta)-(k+\Delta)=t$, both lookups recover the same state. In each case, the remaining offset is zero and the model is asked to evaluate $p$ on $S_c(t)$. Thus, when the two questions differ only in their offsets, TQR yields the same question for answer generation.

\subsection{Recovering the Requested State}
\label{sec:construction}

Two questions can ask for the same property of the same
historical state while referring to that state in different
ways. Once the memory system has located the state, the
same evidence can answer both questions. We therefore
separate \emph{how the question identifies the state} from
\emph{how the memory system recovers its contents}.

\textbf{Resolving the temporal reference.}
For questions about event order, we identify the reference
event and the position of the target relative to it.
In Eq.~\eqref{eq:target}, we count back $k$ steps from
the latest event. When the user names an event at
position $j$, its immediate predecessor and successor
are at $j-1$ and $j+1$, respectively. For questions
about the history of an attribute, we first order its
updates by time. A request for the original value
selects the earliest matching record, whereas a request
about a given date selects the most recent record
available by that date.

\textbf{Recovering the contents of the state.}
Once we have located the target position $t$, we use
the corresponding record directly if it contains the
requested state in full. When a sequence of actions
determines the state of an entity, we retain the prefix
$(z_1,\ldots,z_t)$. This preserves the order of the
relevant actions and excludes those that occurred
after $t$.

In a history of incremental updates, an item can remain
present through many updates that never mention it.
For each occurrence $\ell$ of an item, let $b_\ell$
denote the position at which it first appears and
$d_\ell$ the first position at which it is absent.
We set $d_\ell=m+1$ for items that remain through the
end of the history. The candidate set at $t$ is
\begin{equation}
    \mathcal{L}_t
    =\{\ell\mid b_\ell\leq t<d_\ell\}.
    \label{eq:lines}
\end{equation}
A replacement closes the previous interval and opens
a new one at the same position.

\textbf{Identifying the remaining task.}
TQR removes a temporal condition only when the lookup
has resolved it. Once the memory system has selected
the record immediately preceding a named event, the
model can answer directly from that record. For a
question about the current value of an attribute,
finding its latest update is only part of the task.
The recorded value may have expired even in the
absence of a subsequent update. We therefore supply
its validity status alongside the record and preserve
any temporal condition that the model still needs
to evaluate. Appendices~\ref{app:implementation} describes how we implement
these operations across the five datasets.


\subsection{Evidence Selection and Answer Generation}
\label{sec:evidence}

The original question $q$ determines which historical
state to recover. Once the memory system has returned
$S_c(t)$, the agent must decide which parts of that
state to present to the language model and what to ask
the model about them. As illustrated in
Figure~\ref{fig:framework}(d--e), TQR uses the rebased
question $q'$ at both stages. Let $A_d$ denote the
evidence selection procedure for source $d$ and $M$
the frozen language model. We compute
\begin{equation}
    E = A_d\big(S_c(t),q'\big), \qquad \widehat{a} = M(E,q').
    \label{eq:answer}
\end{equation}
Here, $E$ denotes the selected evidence and $\widehat{a}$
the predicted answer.

\textbf{Evidence selection.}
A temporal expression can be essential for locating
a state yet provide little information about where
to find the requested property $p$ within it.
If we rank passages using $q$, terms that served
only to locate the state can still influence which
passages we select. For large states, we therefore
rank passages by their relevance to $q'$ and retain
the surrounding context needed to interpret them.
When the lookup already returns a short record or
a sequence of relevant events, we pass it to the
model in full.

\textbf{Answer generation.}
We give $M$ the evidence $E$, the rebased question
$q'$, and an instruction specifying the answer format.
Given the original question, the model would have
to infer which temporal operations the memory system
has already performed. The rebased question asks
the model directly for $p$ while preserving any
temporal conditions it still needs to check. To isolate the effect of rebasing at each stage,
we conduct a $2\times 2$ ablation in
Section~\ref{sec:ablation}. We use either $q$ or
$q'$ to select evidence from the same state.
For each choice of retrieval query, we run the
model twice on the same evidence with the same
instruction, once with $q$ and once with $q'$.

\section{Experiments}
\label{sec:experiments}

\subsection{Experimental Settings}
\label{sec:settings}

\textbf{Datasets.} We evaluate TQR on all 8,726 questions from three datasets in MINTEval \citep{mint}. Git Commits and Wiki Revisions contain 200 repository histories and 196 article histories, respectively. The 99 bAbI stories provide event sequences in which the relevant steps depend on the entity and action specified in the question. Across the three datasets, 3,062 questions belong to the \emph{History} category, which we use to study the effect of question rebasing under identical evidence. To examine whether TQR generalizes to other forms of temporal reasoning, we further evaluate it on two additional datasets. ValidMem v1.1 \citep{zhou-etal-2026-validity} contains 466 questions involving memory updates and expiration. TempReason L3 \citep{tan-etal-2023-towards} contains 4,426 test questions that require identifying an event relative to another event. We report the full results on TempReason L3 in Appendix~\ref{app:tempreason}.

    \begin{table*}[!t]
    \centering
    \caption{%
        \textbf{Main results on MINTEval.}
        We report macro exact match (\%), averaging the five question types
        equally within each dataset. Baseline EM scores are computed
        from the per-type results reported in Tables~4 and~8 of \citet{mint}.
        The best and second-best scores in each column are shown in
        \textbf{bold} and \underline{underlined}, respectively.
        The last two rows report gains in percentage points,
        computed before rounding.%
    }
    \label{tab:full}
    \small
    \renewcommand{\arraystretch}{1.18}
    \setlength{\tabcolsep}{4pt}

    \begin{tabularx}{\textwidth}{%
        @{}
        >{\hsize=1.77\hsize\linewidth=\hsize\raggedright\arraybackslash}X
        >{\hsize=1.20\hsize\linewidth=\hsize\centering\arraybackslash}X
        >{\hsize=0.68\hsize\linewidth=\hsize\centering\arraybackslash}X
        >{\hsize=0.75\hsize\linewidth=\hsize\centering\arraybackslash}X
        >{\hsize=0.60\hsize\linewidth=\hsize\centering\arraybackslash}X
        @{}
    }
        \toprule
        \textbf{Method}
        & \mbox{Answering model}
        & \mbox{Git Commits $\uparrow$}
        & \mbox{Wiki Revisions $\uparrow$}
        & \mbox{bAbI $\uparrow$} \\
        \midrule

        \TQRMainGroup{Closed-source answering models}
        SimpleMem~\citep{simplemem}
        & Gemini 3.1 Flash-Lite & 35.62 & 14.24 & 68.60 \\
        \midrule

        \TQRMainGroup{Open-weight answering models}
        RAG~\citep{lewis2020rag}
        & Qwen3.6-35B-A3B & 40.78 & 23.30 & 48.18 \\
        HippoRAG~\citep{gutierrez2025hipporag}
        & Qwen3.6-35B-A3B & 42.14 & 23.86 & 55.00 \\
        MemAgent~\citep{memagent}
        & Qwen3.6-35B-A3B & 49.70 & 36.30 & 51.34 \\
        Mem-$\alpha$~\citep{wang2025memalpha}
        & Qwen3.6-35B-A3B & 24.16 & 25.26 & 64.72 \\
        AtomMem~\citep{huo2026atommem}
        & Qwen3.6-35B-A3B & 25.12 & 13.10 & 46.82 \\
        Full Context~\citep{mint}
        & Qwen3.6-35B-A3B & 32.20 & 16.42 & 33.36 \\
        \midrule

        \TQRMainGroup{Our method}
        \textbf{TQR (Ours)}
        & Qwen3-4B & \underline{55.98} & \underline{43.00} & \underline{89.79} \\
        \textbf{TQR (Ours)}
        & Qwen3.6-35B-A3B & \textbf{57.52} & \textbf{43.37} & \textbf{91.16} \\
        \midrule
        TQR (4B) vs.\ best listed baseline & \textemdash
        & \gain{6.28} & \gain{6.70} & \gain{21.19} \\
        TQR (35B) vs.\ TQR (4B) & \textemdash
        & \gain{1.53} & \gain{0.37} & \gain{1.36} \\
        \bottomrule
    \end{tabularx}
\end{table*}

\textbf{Compared methods.}
On MINTEval, we compare with seven baselines,
including Full Context, RAG \citep{lewis2020rag}, HippoRAG
\citep{gutierrez2025hipporag}, MemAgent \citep{memagent},
Mem-$\alpha$ \citep{wang2025memalpha}, AtomMem
\citep{huo2026atommem}, and SimpleMem \citep{simplemem}.
The first six methods use Qwen3.6-35B-A3B as the answering
model, while SimpleMem uses Gemini 3.1 Flash-Lite.
We evaluate TQR with both Qwen3-4B-Instruct
\citep{qwen} and Qwen3.6-35B-A3B.
On ValidMem, we compare with six baselines of \citet{zhou-etal-2026-validity},
including Top-$k$ without FSM, Supersedure Only,
Expiry Only, Full FSM, MemFSM with a router, and
PromptFilter. We re-evaluate the released predictions
of all six baselines and our predictions using the
same panel of three judges.
On TempReason L3 \citep{tan-etal-2023-towards}, we compare
with TempT5 \citep{tan-etal-2023-towards}, TIAE + GCRL
\citep{yang-etal-2024-enhancing-temporal}, TCR-Agent,
TCR-Former \citep{yang2026tcr}, and STAIR \citep{stair}.
We provide further details on the evaluation settings
and results in Appendix~\ref{app:tempreason}.

    \begin{table*}[!t]
    \centering
    \caption{%
        \textbf{Effect of \method{} on MINTEval History questions.}
        For each model, we hold the evidence fixed and compare the original
        question plus a reminder that the requested time has already been
        selected with the rebased question. We report exact match (\%),
        the net change in correct answers, and the EM gain in percentage
        points (pp) with a paired 95\% bootstrap confidence interval.%
    }
    \label{tab:paired}
    \small
    \renewcommand{\arraystretch}{1.18}
    \setlength{\tabcolsep}{4pt}
    \begin{tabularx}{\textwidth}{%
        @{}
        >{\hsize=1.24\hsize\linewidth=\hsize\raggedright\arraybackslash}X
        >{\hsize=0.83\hsize\linewidth=\hsize\centering\arraybackslash}X
        >{\hsize=1.05\hsize\linewidth=\hsize\centering\arraybackslash}X
        >{\hsize=0.83\hsize\linewidth=\hsize\centering\arraybackslash}X
        >{\hsize=0.91\hsize\linewidth=\hsize\centering\arraybackslash}X
        >{\hsize=0.91\hsize\linewidth=\hsize\centering\arraybackslash}X
        >{\hsize=1.23\hsize\linewidth=\hsize\centering\arraybackslash}X
        @{}
    }
        \toprule
        \textbf{Dataset} & Questions & Reminder $\uparrow$ & \method{} $\uparrow$
        & $\Delta$ Correct & $\Delta$ EM (pp) & 95\% CI (pp) \\
        \midrule
        \TQRDataGroup{Qwen3-4B}
        Git Commits    & 602   & 62.46 & \textbf{75.25} & $+77$  & \gain{12.79} & $[8.37, 17.55]$ \\
        Wiki Revisions & 524   & 67.94 & \textbf{72.52} & $+24$  & \gain{4.58}  & $[1.34, 7.84]$ \\
        bAbI           & 1,936 & 48.40 & \textbf{63.95} & $+301$ & \gain{15.55} & $[12.89, 18.21]$ \\
        \midrule
        \TQRDataGroup{Qwen3.6-35B-A3B}
        Git Commits    & 602   & 72.43 & \textbf{79.40} & $+42$  & \gain{6.98}  & $[3.81, 10.31]$ \\
        Wiki Revisions & 524   & 73.85 & \textbf{75.76} & $+10$  & \gain{1.91}  & $[0.00, 3.98]$ \\
        bAbI           & 1,936 & 39.93 & \textbf{70.82} & $+598$ & \gain{30.89} & $[27.51, 34.21]$ \\
        \bottomrule
    \end{tabularx}
    \vspace{-8pt}
\end{table*}

\textbf{Implementation details.}
We use Qwen3-4B-Instruct \citep{qwen} as our
default language model across all three benchmarks
and additionally evaluate Qwen3.6-35B-A3B on
MINTEval. We keep both models frozen throughout
the experiments and perform inference on NVIDIA
H200 GPUs using bfloat16 precision and greedy
decoding. Further implementation details are
provided in Appendix~\ref{app:implementation}.

\textbf{Evaluation metrics.}
On MINTEval, we report normalized exact match (EM). For the full system, we average EM over Simple, History, Ordering, Counting, and Multi-hop with equal weight per type. For the controlled comparisons, we measure EM on the entire History category of each source. We compute 95\% confidence intervals by resampling complete sessions in 5,000 paired bootstrap draws. We measure answer accuracy on ValidMem and report EM and token F1 on TempReason L3. Appendices~\ref{app:protocol} and~\ref{app:tempreason} provide the evaluation details.

\subsection{Main Results on MINTEval}
\label{sec:main-results}

Table~\ref{tab:full} reports results over 8,726 questions
from Git Commits, Wiki Revisions, and bAbI.
\method{} achieves state-of-the-art macro EM on all three
datasets, attaining 57.52\%, 43.37\%, and 91.16\%,
respectively, with Qwen3.6-35B-A3B.
Notably, even with \textbf{Qwen3-4B} as the answering
model, \method{} outperforms all seven baselines on
each dataset.
Among the evaluated baselines, MemAgent achieves the
highest EM on both Git Commits and Wiki Revisions
using Qwen3.6-35B-A3B.
Despite using a smaller answering model, \method{}
improves upon MemAgent by 6.28 percentage points on
Git Commits and 6.70 percentage points on Wiki Revisions.
On bAbI, \method{} with Qwen3-4B achieves a EM of 89.79\%, outperforming SimpleMem by 21.19 percentage
points.
With the same retrieval procedure, replacing Qwen3-4B
with Qwen3.6-35B-A3B further improves EM by
1.53, 0.37, and 1.36 percentage points on Git Commits,
Wiki Revisions, and bAbI, respectively.
These consistent improvements demonstrate that \method{}
generalizes well across different forms of historical
data and remains effective across language models
of different sizes.

\subsection{Effect of Rebasing with Identical Evidence}
\label{sec:paired}

We investigate \emph{whether explicitly informing the language
model that the requested historical state has already
been selected is sufficient for effective answer generation.}
To this end, we compare \method{} with an explicit reminder
while keeping the language model and the retrieved evidence
fixed for each History question. The reminder condition
retains the original question and explicitly informs the
model that the temporal lookup has been completed, whereas
\method{} reformulates the question relative to the
retrieved state.

As shown in Table~\ref{tab:paired}, with Qwen3-4B,
\method{} improves EM by 12.79, 4.58, and 15.55 percentage
points on Git Commits, Wiki Revisions, and bAbI,
respectively.
Interestingly, these improvements persist when using
Qwen3.6-35B-A3B, with corresponding gains of 6.98,
1.91, and 30.89 percentage points.
We observe the largest improvement on bAbI, where
\method{} increases EM from 39.93\% to 70.82\%
with Qwen3.6-35B-A3B.
These results suggest that even when the language model
is explicitly informed that the temporal lookup has
already been completed, reformulating the question can
substantially improve its ability to use the same
historical evidence.

    \begin{table}[t]
\centering
\caption{\textbf{Ablation of \method{} on Git Commits.} Rows vary the query used to select code lines. Columns vary the question the model answers using those lines. Each cell reports EM (\%) and the number of correct answers among 602 History questions.}
\label{tab:factor}
\normalsize
\renewcommand{\arraystretch}{1.08}
\setlength{\tabcolsep}{4pt}
\begin{tabularx}{0.94\linewidth}{l *{2}{>{\centering\arraybackslash}X} c}
\toprule
 & \multicolumn{2}{c}{Question for the model} & \\
\cmidrule(lr){2-3}
Retrieval & Original & Rebased & $\Delta$ EM (pp)\\
\midrule
Original & 62.29 (375) & 74.92 (451) & \gain{12.62}\\
\rowcolor{TableHighlight}
Rebased & 63.46 (382) & \textbf{75.25} (453) & \gain{11.79}\\
\bottomrule
\end{tabularx}
\vspace{-8pt}
\end{table}

\subsection{Ablation Study on Git Commits}
\label{sec:ablation}

In \method{}, the rebased question is used for both
evidence selection and answer generation.
Consequently, the performance improvement may arise
from retrieving more relevant evidence, from improving
how the language model interprets the retrieved evidence,
or from a combination of both \citep{li-etal-2026-dvcqr,jang-etal-2026-ask}.
To investigate the relative contributions of these
two stages, we conduct a $2\times2$ ablation study
on all 602 History questions from Git Commits
using Qwen3-4B.

We independently vary whether the original or rebased
question is used at each stage.
Let $q_0=q$ and $q_1=q'$ denote the original and
rebased questions, respectively.
For each recovered state $S_c(t)$, we compute
\begin{equation}
    E_i = A_d(S_c(t),q_i),
    \qquad
    \widehat{a}_{ij} = M(E_i,q_j).
    \label{eq:ablation}
\end{equation}
Here, $i,j\in\{0,1\}$ specify the question used for
evidence selection and answer generation, respectively.
All four settings share the same recovered repository
snapshot and answer instruction.
Within each row of Table~\ref{tab:factor}, the model
receives exactly the same code excerpts.

\textbf{Effect of rebasing for answer generation.}
As shown in Table~\ref{tab:factor}, when using the
original question for retrieval, \method{} improves
EM from 62.29\% to 74.92\% by rewriting only the
question presented to the language model.
We observe a similar improvement when using the
rebased question for retrieval, increasing EM from
63.46\% to 75.25\%.

\textbf{Relative contributions of the two stages.}
Interestingly, rebasing during evidence selection
improves EM by only 0.75 percentage points on
average, compared with 12.21 percentage points
for rebasing during answer generation. Rebasing
only the question presented to the language model yields 76
additional correct answers, compared with 78 when rebas-
ing at both stages. These results suggest that most of the
improvement on Git Commits comes from reformulating
the question after retrieval, allowing the language model to
make better use of the evidence it has already obtained.

\begin{figure}[t]
    \centering
    \includegraphics[width=\linewidth]{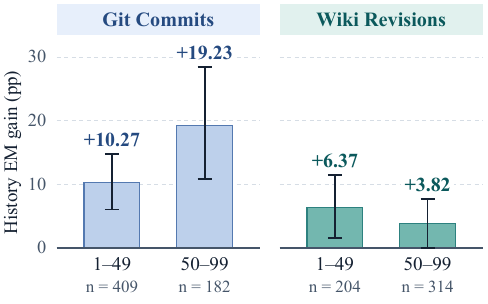}
    \caption{%
        \textbf{Effect of TQR at different offsets with Qwen3-4B.}
        Bars show the gain in History EM over the explicit
        reminder in percentage points. Error bars show paired
        95\% bootstrap confidence intervals over sessions.
        Offsets count commits for Git and edits for Wikipedia.
        $n$ denotes the number of questions in each range.%
    }
    \label{fig:distance}
    \vspace{-8pt}
\end{figure}

\subsection{Effect of the Requested Offset}
\label{sec:offset}

We further examine how the improvements vary with
the number of steps between the latest state and
the one requested by the user. Among the 602 Git
Commits and 524 Wiki Revisions History questions,
11 and 6 questions, respectively, refer to the
latest state ($k=0$). We therefore group the
remaining 591 Git Commits and 518 Wiki Revisions
questions into two offset ranges, 1--49 and
50--99 steps. Figure~\ref{fig:distance} reports
the EM improvements over the explicit reminder,
with paired 95\% bootstrap confidence intervals
obtained by resampling sessions. For questions about a state 50--99 commits in
the past, \method{} improves EM on Git Commits
from 57.14\% to 76.37\%. For Wiki Revisions
questions spanning 50--99 edits, \method{}
improves EM from 72.29\% to 76.11\%.
At shorter offsets of 1--49 steps, the corresponding
gains are 10.27 and 6.37 percentage points on
Git Commits and Wiki Revisions, respectively.

\subsection{Generalization beyond MINTEval}
\label{sec:validmem}

\textbf{Memory validity on ValidMem.}
On MINTEval, the question often specifies how many steps to go back. On ValidMem, the user may instead ask for the original value of an attribute or whether a previous statement still holds. A later update can replace an earlier value, and a record can expire even when no update follows. We use ValidMem to test whether TQR can handle both kinds of change.

    \begin{table}[!t]
    \centering
    \caption{%
        \textbf{Answer accuracy on ValidMem v1.1.}
          We report accuracy (\%) on Updates, Expiry, and Mixed, and overall accuracy.
    }
    \label{tab:validmem}
    \small
    \renewcommand{\arraystretch}{1.15}
    \setlength{\tabcolsep}{2pt}

    \begin{tabularx}{\columnwidth}{l c *{2}{>{\centering\arraybackslash}X} c}
        \toprule
        \textbf{Method} & \textbf{Updates} & \textbf{Expiry}
        & \textbf{Mixed} & \textbf{Overall} \\
        \midrule
        Top-$k$ without FSM & 72.94 & 62.76 & 64.00 & 66.74 \\
        Supersedure only    & 85.29 & 65.31 & 61.00 & 71.67 \\
        Expiry only         & 65.88 & \underline{75.00} & \textbf{79.00} & 72.53 \\
        Full FSM            & 83.53 & 74.49 & 71.00 & 77.04 \\
        MemFSM + router     & 80.59 & 72.45 & \underline{75.00} & 75.97 \\
        PromptFilter        & \underline{91.76} & 74.49 & 60.00 & \underline{77.68} \\
        \midrule
        \rowcolor{TableHighlight}
        \textbf{TQR (ours)} & \textbf{94.12} & \textbf{76.02}
        & \textbf{79.00} & \textbf{83.26} \\
        \bottomrule
    \end{tabularx}
    \vspace{-8pt}
\end{table}

We further investigate whether \method{} generalizes
to settings where historical information can be
updated or expire. Unlike MINTEval, where questions
typically specify a particular historical state,
ValidMem additionally requires determining whether
the retrieved information remains valid at the
requested time. In this setting, \method{} removes
the temporal conditions resolved during record
selection while preserving those required to
evaluate memory validity. Among the 466 questions,
\method{} reformulates 169 questions and retains
the original wording of the remaining 297. We use the predictions released by
\citet{zhou-etal-2026-validity} for six baseline
configurations and re-evaluate them alongside
our predictions using our own panel of three
LLM judges (Appendix~\ref{app:validmem}).
As shown in Table~\ref{tab:validmem}, \method{}
achieves the highest overall accuracy of 83.26\%,
outperforming the strongest baseline, PromptFilter.
Interestingly, we observe the largest improvement
on questions involving both memory updates and
expiration, where \method{} improves accuracy from
60.00\% to 79.00\%.
Although these questions account for only 21.46\%
of the evaluation set, they contribute 19 of the
26 additional correct answers over PromptFilter.

\textbf{Event ordering on TempReason L3.}
We further evaluate \method{} on TempReason L3,
where questions identify a historical event through
its temporal relation to another event.
With the same retrieved record and explicit
reminder, \method{} improves EM from 94.85\%
to 98.22\% across all 4,426 questions.
These results demonstrate that \method{} also
generalizes to temporal references defined through
event ordering. We provide the complete experimental
setting and results in Appendix~\ref{app:tempreason}.

\section{Conclusion}

We introduce TQR, a training-free
framework that treats retrieval as \emph{partial query execution}
in long-horizon memory tasks.
By distinguishing the temporal conditions used to locate a
historical state from those needed to answer the question,
TQR enables language models to make better use of the same
historical evidence.
Experiments demonstrate SOTA performance across all five datasets.
On MINTEval, both Qwen3-4B and Qwen3.6-35B-A3B benefit from
rebasing, with the larger model achieving higher EM
on all three datasets.
Our ablation study shows that rewriting the
question after retrieval accounts for most of the improvement.
This finding motivates exploring whether long-horizon agents
can avoid redundant reasoning by reformulating a user's request
as successive tool calls complete parts of it.

\clearpage

\section*{AI Use Statement}

We used generative AI tools to assist with code analysis and manuscript 
refinement.
These tools also assisted in checking the consistency
between our mathematical formulations and implementation,
as well as discussing experimental observations.
All AI-assisted content was reviewed and verified by
the authors, who take full responsibility for the
methodology, experimental results, scientific claims,
and the final content of this paper.

\section*{Impact Statement}

This work aims to improve how language model agents use
information accumulated over long interactions.
Our approach may help developers trace changes in software
repositories and researchers examine how claims in a document
evolve across revisions.
Although our experiments focus on temporal question answering,
the underlying principle of reformulating a request as each
step is completed may also benefit agents that rely on
multiple tools.
We recognize that earlier versions of a document may contain
sensitive information that has since been removed.
Users may also mistake historical information for current
facts if an answer omits the original time reference.
We encourage developers to enforce access controls on
historical records and to clearly indicate which version
supports each answer and what time it refers to.

\bibliography{references}
\bibliographystyle{icml2027}
\clearpage
\onecolumn
\appendix

\section{Implementation Details}
\label{app:implementation}

\subsection{Models and Inference}
\label{app:inference}

We use Qwen3-4B-Instruct-2507 \citep{qwen} as our
default language model on MINTEval, ValidMem, and
TempReason L3. On MINTEval, we additionally evaluate
Qwen3.6-35B-A3B on all 8,726 questions and repeat
the controlled comparison on History questions.
Both models remain frozen throughout the experiments.

We run the 4B model on two NVIDIA H200 GPUs with
one replica per inference process. We use Transformers
5.15 and PyTorch 2.13 with scaled dot-product
attention. We run the 35B model on a single NVIDIA
H200 GPU using vLLM 0.27.0. Each model uses its
native tokenizer and chat template.

\subsection{Hyperparameter Settings}
\label{app:hyperparameters}

Table~\ref{tab:hyperparameters} summarizes the
inference and retrieval settings for the three
benchmarks. When comparing the two language models
on MINTEval, we use the same evidence, prompt
content, and generation budget for each question.
We also keep the retrieval and generation budgets
fixed across the four experimental conditions
in the Git Commits ablation study.

\begin{table}[!ht]
    \centering
    \caption{\textbf{Inference and retrieval settings across benchmarks.}
    Evidence lengths are measured in characters and generation
    limits in newly generated tokens. On Git Commits, we allow
    64 tokens for direct historical queries and 48 for the
    remaining generation requests.}
    \vspace{4pt}
    \setlength{\tabcolsep}{23pt}
    \resizebox{\linewidth}{!}{
    \begin{tabular}{lcc}
        \toprule
        \textbf{Component}
        & \textbf{Hyperparameter}
        & \textbf{Value} \\
        \midrule

        \rowcolor{gray!10}
        \multicolumn{3}{l}{\textit{Model inference}} \\
        Both models & Weight precision & BF16 \\
        Both models & Decoding strategy & Greedy \\
        Qwen3.6-35B-A3B & Maximum sequence length & 4,096 tokens \\
        Qwen3.6-35B-A3B & Maximum tokens per batch & 8,192 tokens \\
        Qwen3.6-35B-A3B & Maximum concurrent sequences & 112 \\
        \midrule

        \rowcolor{gray!10}
        \multicolumn{3}{l}{\textit{MINTEval}} \\
        All three datasets & Thinking mode & Disabled \\
        Git Commits & Number of top-ranked lines & 10 \\
        Git Commits & Maximum evidence length & 5,500 characters \\
        Git Commits & Maximum generation length & 48 or 64 tokens \\
        Wiki Revisions & Full-revision length threshold & 2,700 characters \\
        Wiki Revisions & Number of opening segments & 2 \\
        Wiki Revisions & Maximum evidence length & 3,000 characters \\
        Wiki Revisions & Maximum generation length & 28 tokens \\
        bAbI & Evidence selection & Full event prefix \\
        bAbI & Maximum generation length & 7 tokens \\
        \midrule

        \rowcolor{gray!10}
        \multicolumn{3}{l}{\textit{ValidMem v1.1}} \\
        Candidate sampling & Number of distractors & 15 \\
        Candidate sampling & Random seed & 42 \\
        Record selection & Number of retrieved records & 10 \\
        Project status & Default validity window & 14 days \\
        \midrule

        \rowcolor{gray!10}
        \multicolumn{3}{l}{\textit{TempReason L3}} \\
        Event ordering & Primary sorting key & Start month \\
        Event ordering & Tie-breaking key & End month \\
        Event selection & Number of selected records & 1 \\
        \bottomrule
    \end{tabular}
    }
    \label{tab:hyperparameters}
\end{table}

\clearpage
\subsection{MINTEval}
\label{app:minteval}

We use the original question to determine which
events count toward the requested temporal offset.
We number these events starting from one. Once
the memory system has recovered the requested
historical state, we remove the expression that
specifies how far to go back in the history and
adjust the verb tense where necessary. We retain
dates and other temporal constraints that describe
the requested information. These transformations
are deterministic and require no additional
language model calls.

\textbf{Git Commits.} We process the initial repository snapshot and subsequent diffs in chronological order. For each
line occurrence $\ell$, we record the commit
$b_\ell$ at which it is introduced and the first
commit $d_\ell$ at which it is absent. We set
$d_\ell=m+1$ for lines that remain through the
final commit, where $m$ denotes the total number
of commits. When a line is replaced, we close
its validity interval and open a new interval
for the replacement at the same commit.
When the text at a position specified in a diff
disagrees with the expected text, we use the
nearest matching occurrence in the same file. At commit $t$, we retain all line occurrences
satisfying $b_\ell\leq t<d_\ell$. We rank these
lines using file path matches, lexical overlap,
quoted literals, and patterns associated with
the requested value. We retain the highest-ranked
lines together with their neighboring lines in
the same file that are present at $t$. We then
remove duplicates and construct the final excerpt
within the evidence budget specified in
Table~\ref{tab:hyperparameters}.
We instruct the language model to return the
literal value from the supplied snapshot,
including complete paths and URLs when applicable.

\textbf{Wiki Revisions.} Each revision contains the complete article following an edit. We directly select the revision
corresponding to the requested position and
provide its complete text when the article length
falls within the threshold specified in
Table~\ref{tab:hyperparameters}.
For longer articles, we retain the opening
segments and rank passages by lexical overlap
with the rebased question. We include neighboring
segments to preserve the surrounding context
and restore the original passage order before
presenting the resulting excerpt to the language
model.

\textbf{bAbI.} We extract movements, acquisitions, and drops
from the observations. A transfer contributes
a drop for the giver and an acquisition for
the recipient. We retain events matching the
entity and action specified in the question.
We then supply the corresponding observations
in chronological order, ending with the
requested event.

\textbf{Questions involving multiple states.}
Some questions require information from several
historical states. For Git Commits, we track
changes to a field by grouping occurrences
according to their file paths and the text
surrounding their values. For Wiki Revisions,
we record the revisions containing each passage
and use their timestamps to estimate how long
the passage remained in the article. For bAbI,
we count and compare actions over the selected
event sequences.

\subsection{ValidMem v1.1}
\label{app:validmem-implementation}

We reconstruct each candidate pool by adding
randomly sampled distractors and hide record
identifiers and evidence labels from the language
model. We rank candidate records by their lexical
overlap with the question, giving greater weight
to less frequent terms. In the first model call,
we ask Qwen3-4B to group the highest-ranked
records according to the entity and attribute
they describe. For questions about the original value of an
attribute, we select the earliest matching
record. Otherwise, we select the most recent
matching record available by the requested date.
We determine whether the selected record remains
valid using its expiration date when available.
For project status records without an explicit
expiration date, we use the default validity
window specified in Table~\ref{tab:hyperparameters}. We remove only the temporal conditions that
have already been resolved during record
selection. In the second model call, we provide
the selected records, their validity status,
and the reformulated question. This allows the
language model to determine whether the selected
information still applies at the requested time.

\subsection{TempReason L3}
\label{app:tempreason-implementation}

We use the \texttt{question} and
\texttt{fact\_context} fields provided in the
ReasonQA setting \citep{tan-etal-2023-towards}.
We order the records by start month, breaking
ties by end month, and identify the record
corresponding to the event mentioned in the
question. For questions involving a
\emph{before} relation, we select the immediately
preceding record. For questions involving an
\emph{after} relation, we select the immediately
following record.

In both conditions, we provide Qwen3-4B with
the same record and the same reminder that the
requested period has already been located.
One condition retains the original question.
In the other, TQR removes the \emph{before}
or \emph{after} clause used to locate the
requested event and asks the language model
directly about the selected event.

\section{Additional Experimental Results}
\label{app:additional-results}

\subsection{Memory Updates and Expiration on ValidMem}
\label{app:validmem-results}

We evaluate all 466 questions in ValidMem v1.1
\citep{zhou-etal-2026-validity}, including the
69 questions for which no valid supporting
memory is available. TQR reformulates 169
questions and leaves the remaining 297
unchanged. Table~\ref{tab:validmem} reports
accuracy for each question type under the
same panel of judges. Compared with PromptFilter, TQR answers four
additional questions correctly on Updates,
three on Expiry, and 19 on Mixed. These
correspond to accuracy improvements of 2.35,
1.53, and 19.00 percentage points, respectively.
The largest improvement occurs on Mixed,
where questions involve both memory updates
and expiration. Among the 26 additional
correct answers obtained by TQR across the
full benchmark, 19 come from this category.

\subsection{TempReason L3}
\label{app:tempreason}

\textbf{Motivation.}
We further investigate whether TQR generalizes to
different forms of temporal reference. In MINTEval,
historical questions typically specify an offset
from the end of a history. In TempReason L3
\citep{tan-etal-2023-towards}, questions instead
identify an event through its temporal relation
to another event. Although the two settings
differ in how the requested state is located,
both involve a temporal operation that the memory
system can complete before answer generation.
This allows us to examine whether the benefits
of TQR extend beyond questions involving
relative offsets.

\textbf{Experimental setting.}
We evaluate all 4,426 test questions under the
ReasonQA setting, where each question is accompanied
by relevant historical facts and their time intervals.
We follow the procedure described in
Appendix~\ref{app:tempreason-implementation}.

A natural alternative to question rebasing is to
explicitly inform the language model that the
requested event has already been located.
To examine whether TQR provides additional benefits,
we compare the original and rebased questions
under the same explicit reminder. For each question,
we keep the selected record, the answer format,
and the frozen Qwen3-4B model fixed. \textbf{The two
conditions differ} only in whether the temporal
clause used to locate the event remains in the
question.

    \begin{table}[!ht]
    \centering
    \caption{%
        \textbf{Event ordering on TempReason L3.}
        We report exact match (EM) and token F1.
        TempT5, TIAE + GCRL, and our two runs use ReasonQA.
        We report TCR and STAIR results under their original settings.
        For each of the 4,426 questions, both prompts give Qwen3-4B
        the same record and remind it that the requested event has
        already been located. TQR removes the \emph{before} or \emph{after}
        clause used to select that record.%
    }
    \label{tab:tempreason}
    \small
    \renewcommand{\arraystretch}{1.15}
    \setlength{\tabcolsep}{5pt}

    \begin{tabularx}{\linewidth}{%
        >{\hsize=1.56\hsize\linewidth=\hsize\raggedright\arraybackslash}X
        >{\hsize=1.04\hsize\linewidth=\hsize\centering\arraybackslash}X
        *{2}{>{\hsize=0.70\hsize\linewidth=\hsize\centering\arraybackslash}X}
    }
        \toprule
        \textbf{Method} & \textbf{Backbone}
        & \textbf{EM}~$\uparrow$ & \textbf{F1}~$\uparrow$ \\
        \midrule

        TempT5~\citep{tan-etal-2023-towards}
        & T5-base & 81.10 & 86.10 \\
        TIAE + GCRL~\citep{yang-etal-2024-enhancing-temporal}
        & T5-base & 93.60 & 94.40 \\
        TCR-Agent~\citep{yang2026tcr}
        & GPT-5.4 & 93.20 & 95.60 \\
        TCR-Former~\citep{yang2026tcr}
        & Qwen3-8B & 95.40 & 97.10 \\
        STAIR~\citep{stair}
        & Qwen2.5-7B & 94.90 & 97.07 \\
        STAIR~\citep{stair}
        & Qwen3-8B & \underline{96.18} & 97.83 \\
        STAIR~\citep{stair}
        & Qwen3-14B & 95.96 & 97.73 \\
        STAIR~\citep{stair}
        & GPT-4o-mini & 96.16 & \underline{97.84} \\
        \midrule

        Original question + reminder
        & Qwen3-4B & 94.85 & 96.18 \\
        \rowcolor{TableHighlight}
        \textbf{TQR + reminder}
        & Qwen3-4B & \textbf{98.22} & \textbf{98.66} \\
        \bottomrule
    \end{tabularx}
\end{table}

\textbf{Effect of question rebasing.}
As shown in Table~\ref{tab:tempreason}, TQR improves
exact match from 94.85\% to 98.22\% and token F1
from 96.18 to 98.66. Interestingly, TQR corrects
150 previously incorrect answers while introducing
only one new error, reducing the total number of
errors by 65.35\%. These results suggest that even
when the model is explicitly informed that the
requested event has already been located, retaining
the original temporal relation in the question
can still interfere with answer generation.

\textbf{Comparison with prior work.}
TQR achieves the highest exact match and token F1
among the methods in Table~\ref{tab:tempreason}.
Under the ReasonQA setting, TQR outperforms
TIAE + GCRL \citep{yang-etal-2024-enhancing-temporal}
by 4.62 points in exact match and 4.26 points
in token F1. Across the other reported L3 settings,
STAIR \citep{stair} achieves the highest exact
match with Qwen3-8B (96.18\%) and the highest
token F1 with GPT-4o-mini (97.84).
TQR further exceeds these scores by 2.04 and
0.82 points, respectively.

\section{Evaluation Protocols}
\label{app:protocol}

\subsection{MINTEval}
\label{app:mint-evaluation}

\textbf{Answer generation.}
During development, we inspected examples and
aggregate results. For the full evaluation,
we construct the inputs from the ordered
observations, timestamps, and user questions.
We join predictions with reference answers
and question types only after inference. Among the 8,726 questions, 3,863 require
language model inference, including 1,018
questions from Git Commits, 933 from Wiki
Revisions, and 1,912 from bAbI.
Deterministic operations answer the remaining
4,863 questions, including all non-History
questions on bAbI. Each question requiring language model inference
is answered in a single generation call.
We allow up to 48 or 64 generated tokens for
Git Commits, depending on the generation
procedure, with a limit of 64 tokens for
direct historical queries. We allow up to
28 tokens for Wiki Revisions and 7 tokens
for bAbI. We score all outputs, including
those that reach the generation limit.

\textbf{Answer normalization.}
We remove surrounding whitespace and
source-specific quotation delimiters from
the generated answers. Following \citet{mint},
we replace commas with spaces, convert text
to lowercase, remove punctuation and the
words \emph{a}, \emph{an}, \emph{the},
and \emph{and}, and collapse consecutive
whitespace. A prediction is considered correct
if its normalized form exactly matches the
normalized reference answer.

\textbf{Comparison with an explicit reminder.}
For the 3,062 History questions in
Table~\ref{tab:paired}, we keep the historical
evidence and answer format instruction fixed
across the two conditions.
In the reminder condition, we prepend the
following instructions to the original question.
\begin{list}{\labelitemi}{%
    \setlength{\topsep}{0pt}%
    \setlength{\partopsep}{0pt}%
    \setlength{\parsep}{0pt}%
    \setlength{\itemsep}{2pt}%
}
    \item \textbf{Git Commits.}
    \emph{Do not search back again. The data
    already corresponds to the requested time.}

    \item \textbf{Wiki Revisions.}
    \emph{The requested version has already been
    selected. Do not go back again.}

    \item \textbf{bAbI.}
    \emph{This list already ends at the requested
    point in time. Do not go back again.}
\end{list}

In the TQR condition, we directly present the
rebased question to the language model without
adding the explicit reminder. For Wiki Revisions,
both conditions retain the same instruction
indicating that the requested revision has
already been selected. 

For Qwen3-4B, we perform \textbf{separate inference runs} for
the full-system evaluation in Table~\ref{tab:full}
and the paired comparison in Table~\ref{tab:paired}.
The two TQR runs yield identical exact-match outcomes
on 99.87\% of the History questions.

For Qwen3.6-35B-A3B, TQR leaves the original
question unchanged for 13 Git Commits questions.
In addition, 24 bAbI questions are answered
directly through deterministic operations
without language model inference. We use the
same predictions for these 37 questions in both
conditions and retain them in the evaluation.

\textbf{Retrieval and answer generation
ablation.}
For the $2\times2$ ablation study in
Table~\ref{tab:factor}, we independently vary
the question used for evidence selection and
the question presented to Qwen3-4B-Instruct.
Each stage uses either the original or the
rebased question, yielding four configurations. We recover the same historical state across
all four configurations. For each retrieval
query, we reuse the selected evidence across
the two answer generation conditions.
We omit the additional reminder in this
experiment to isolate the contribution of
question reformulation at each stage.

\textbf{Paired resampling.}
We draw 5,000 paired bootstrap samples, resetting the NumPy random
generator to seed 41720 for each dataset.
For a dataset containing $V$ sessions, we
sample $V$ session indices
$v_1,\ldots,v_V$ independently and uniformly
with replacement. We use the same sampled
sessions across all conditions and retain
all questions belonging to each selected
session. For the full-system comparison across language
models, we recompute macro EM for each bootstrap
sample before calculating the difference
between the two models. For the History comparisons, let $n_v$ denote
the number of History questions in session $v$
and let $h_v$ denote the vector of correct
answer counts across the corresponding
experimental conditions. Given a vector of
contrast weights $w$, we compute the difference
in percentage points for each bootstrap sample
as
\begin{equation}
    D(w)=100\,
    \frac{
        w^\top\sum_{r=1}^{V}h_{v_r}
    }{
        \sum_{r=1}^{V}n_{v_r}
    }.
    \label{eq:bootstrap-contrast}
\end{equation}

For the comparison in Table~\ref{tab:paired},
we order the two conditions as TQR and the
explicit reminder and use $w=(1,-1)$.

For the ablation study in Table~\ref{tab:factor},
we order the four conditions as
$(00,01,10,11)$ following Eq.~\eqref{eq:ablation}.
The average effects of rebasing during evidence
selection and answer generation are computed
using the following contrast weights:
\begin{align}
    w_{\mathrm{retrieval}}
    &= \tfrac{1}{2}(-1,-1,1,1),\\
    w_{\mathrm{generation}}
    &= \tfrac{1}{2}(-1,1,-1,1).
\end{align}
The difference between the two effects is
computed using $w=(0,1,-1,0)$.
The 95\% confidence interval for the retrieval
effect is $[-0.83,2.36]$ percentage points.
All performance differences are computed
before rounding.

\subsection{ValidMem v1.1}
\label{app:validmem}

\textbf{Answer evaluation.}
We apply the grading prompt of
\citet{zhou-etal-2026-validity} to our predictions
and the released answers for the six baseline
configurations reported in their Tables~4 and~13.
We use the same panel of three judges for all
seven systems and hide system names during
evaluation. We retain Claude Sonnet 4.6 and replace GPT-4o
and Gemini 2.5 Pro with GPT-6.1 Sol and
Gemini 4 Argon. An answer is considered correct
if at least two of the three judges accept it.
We compute answer accuracy as the proportion
of accepted answers across all 466 questions.

\textbf{Confidence intervals.}
We estimate the uncertainty of the accuracy
gain over PromptFilter using 10,000 paired
bootstrap samples. In each sample, we draw
questions with replacement and evaluate
both methods on the same sampled questions.
We then compute the difference in answer
accuracy between the two methods.

\subsection{TempReason L3}
\label{app:tempreason-evaluation}

\textbf{Evaluation metrics.}
We use the SQuAD evaluation script from
\texttt{datasets} 2.14.7 to compute normalized
exact match and token F1. For questions with
multiple reference answers, we take the
highest exact match and token F1 scores
over the references separately. We average
each metric across the 4,426 test questions.

\textbf{Confidence intervals.}
Multiple questions in TempReason L3 may refer
to the same subject and share the same
underlying historical records. We therefore
resample subjects when estimating confidence
intervals. Specifically, we draw 5,000 paired
bootstrap samples from the 981 subjects with
replacement, keeping all questions associated
with each selected subject together. We use
the same sampled subjects for both conditions
and compute the difference in exact match
for each sample.

\end{document}